\documentclass[letterpaper]{article} 
\usepackage{aaai2027}  
\usepackage[hyphens]{url}  
\usepackage{graphicx} 
\usepackage{natbib}  
\usepackage{caption} 
\usepackage{algorithm}
\usepackage{algorithmic}

\usepackage{newfloat}
\usepackage{listings}
\DeclareCaptionStyle{ruled}{labelfont=normalfont,labelsep=colon,strut=off} 
\floatstyle{ruled}
\newfloat{listing}{tb}{lst}{}
\floatname{listing}{Listing}

\usepackage{booktabs}

\usepackage{amsmath}
\usepackage{amssymb}
\usepackage{multirow}

\title{DepM$^3$: Modality-Agnostic Mixture-of-Experts with Mamba for Depression Detection}
\author {
    Junyeop Cha\textsuperscript{\rm 1},
    Eunil Park\textsuperscript{\rm 1, \rm 2}\corresponding
}
\affiliations {
    \textsuperscript{\rm 1}Department of Applied Artificial Intelligence, Sungkyunkwan University\\
    \textsuperscript{\rm 2}Robotic Intelligence Laboratory, Jaume I University \\
    jycha95@g.skku.edu, eunilpark@skku.edu
}

\begin{document}

\maketitle

\begin{abstract}
Multimodal depression detection has gained significant attention; however, most existing approaches assume complete modality availability at the inference time. Addressing this limitation requires both adaptive fusion that adjusts computation based on the available modalities and temporal modeling for the long behavioral sequences typical of depression analysis, two capabilities that existing methods rarely provide jointly. We propose DepM$^3$, a modality-agnostic framework that unifies long-range temporal modeling with modality-aware conditional computation for robust multimodal depression detection. DepM$^3$ introduces a two-stage mixture-of-experts mechanism: (1) a Modality-aware MoE that adapts modality-specific features prior to fusion and (2) post-CoSSM MoE that routes fused representations based on explicit modality presence scores, enabling adaptive computation where experts specialize in different modality subsets. A diversity-regularized multi-encoder ensemble further captures complementary depression indicators, improving robustness in incomplete modality scenarios. Built on a Mamba-based state space model, the framework achieves linear-time sequence processing suited to the temporally diffuse patterns that are characteristic of depression. We conduct comprehensive experiments on two post-level benchmarks (D-Vlog and LMVD), one user-level longitudinal benchmark (MUD3), and one clinical interview benchmark (DAIC-WoZ), comparing them with both full-modality and missing-modality-oriented baselines. DepM$^3$ achieves mean F1-scores of 85.41\%, 80.05\%, and 50.60\% on D-Vlog, MUD3, and DAIC-WoZ, respectively, outperforming full- and missing-modality baselines on these three benchmarks, remaining competitive on LMVD, and degrading gracefully under global, segment-level, and noise-corrupted modality conditions.
\end{abstract}

\begin{links}
    \link{Code}{https://github.com/dxlabskku/DepM3}
\end{links}

\section{Introduction}
Depression manifests through heterogeneous behavioral signals, including speech prosody, facial dynamics, and linguistic semantics, which span audio, visual, and textual modalities, each individually subtle yet collectively informative. Fusing these complementary modalities consistently outperforms unimodal approaches~\cite{cummins2015review,kumar2025multimodal}, making joint multimodal reasoning essential as multimedia systems increasingly serve healthcare applications, such as depression screening.

Despite this motivation, existing multimodal depression detection methods remain limited in scope. Most are restricted to audio-visual fusion, treating text as auxiliary or entirely unavailable owing to dataset constraints~\cite{yoon2022d,he2025lmvd}. More critically, they assume that all modalities are reliably present at inference time~\cite{ma2021smil,zhao2021missing,chen2026towards}, an assumption that rarely holds in real-world multimedia pipelines, where uploads may lack audio, videos may be occluded~\cite{parthasarathy2020training}, and sometimes only text is available. Models validated under modality-complete settings therefore degrade silently once deployed, precisely where reliable screening matters most. Prior work on modality-robust learning~\cite{liu2023m3ae,meng2024multi,azad2025addressing} and compensation strategies~\cite{zhang2022m3care} addresses this problem, but typically with heavyweight architectures that are impractical for depression detection, where long-range temporal dynamics must be captured under strict latency and memory constraints.

These limitations point to two requirements for practical deployment: (1) adaptive fusion that adjusts to the available modalities and (2) temporal modeling for long behavioral sequences. The latter follows from the clinical nature of depression: its cues appear as sustained behavioral changes, such as psychomotor retardation and reduced speech variability, rather than isolated momentary events~\cite{sobin1997psychomotor}. Capturing such cues requires processing sequences that span several minutes (\textit{e.g.}, 160 hours across 961 vlogs in D-Vlog~\cite{yoon2022d}), and at such lengths, the quadratic cost of self-attention becomes a practical bottleneck~\cite{tay2022efficient}. State-space models (SSMs)~\cite{gu2022efficiently,gu2023mamba} offer linear-time sequence processing that is well suited to these temporally diffuse patterns, whereas Mixture-of-Experts (MoE)~\cite{fedus2022switch} complements them by activating only the experts relevant to each input.

We propose DepM$^3$, a modality-agnostic framework for multimodal depression detection that unifies temporal modeling with modality-aware conditional computation. Building on DepMamba~\cite{yedepmamba}, DepM$^3$ extends SSMs to jointly process trimodal inputs while dynamically adapting the fusion based on modality availability. Our contributions are summarized as follows:

\begin{itemize}
    \item \textbf{Presence-conditioned two-stage MoE.} We introduce a two-stage MoE, comprising a Modality-aware MoE (a FiLM-conditioned, pre-fusion stage) and a post-CoSSM MoE, that treats modality presence as a first-class routing signal, allowing experts to specialize in different modality subsets.
    
    \item \textbf{Diversity-regularized multi-encoder ensemble.} Multiple independent encoders trained with an explicit diversity loss capture complementary depression indicators that a single encoder may miss, thereby improving robustness under incomplete modalities.
    
    \item \textbf{Comprehensive evaluation across granularities and domains.} We evaluate DepM$^3$ on post-, user-level, and clinical interview benchmarks against both full- and missing-modality-oriented baselines, with a robustness protocol covering global removal, segment-level masking, and noise corruption.
\end{itemize}

To our knowledge, this is the first modality-agnostic depression detection framework evaluated at both post- and user-level granularities.

\begin{figure*}[t]
    \centering
    \includegraphics[width=0.95\linewidth]{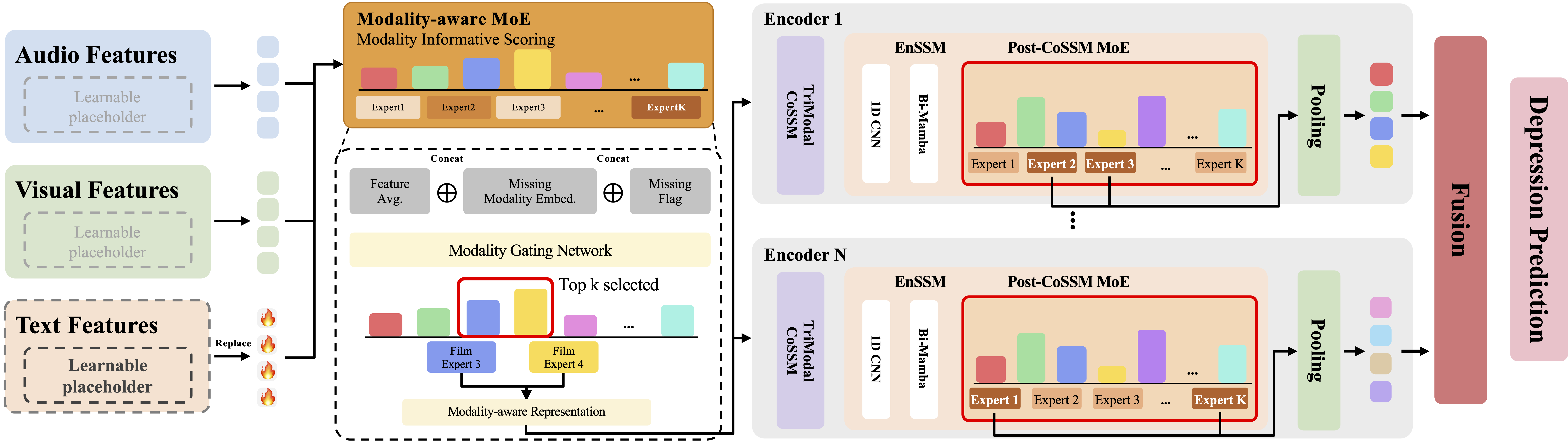}
    \caption{Overall architecture of DepM$^3$.}
    \label{fig:overview}
\end{figure*}

\section{Related Work}

\subsection{Multimodal Depression Detection}
Multimodal approaches become the dominant paradigm for depression detection, leveraging complementary cues from audio, visual, and textual modalities~\cite{yedepmamba,wang2025simma,xu2025depression}. Integrating speech prosody, facial expressions, and language features consistently improves performance over unimodal models~\cite{kumar2025multimodal} and has been further explored through MLP-based fusion~\cite{sun2022cubemlp} and self-supervised audio representation learning~\cite{zhang2021depa}. Despite these advances, most existing studies implicitly assume stable modality availability at inference time, an assumption that rarely holds in real-world scenarios~\cite{ma2021smil,zhao2021missing,chen2026towards}.

\subsection{Missing Modalities and Conditional Computation}
Multimodal data are inherently imperfect; for example, audio can be corrupted by noise, and visual signals can be degraded by occlusion~\cite{parthasarathy2020training}. Prior studies address missing modalities with zero-padding, modality dropout, or cross-modal reconstruction~\cite{wang2023multi,lee2023multimodal,hu2024novel}, but these operate at the representation level and retain fixed computation paths; therefore, performance still degrades sharply under inference-time modality shifts. Conditional computation, most notably MoE, instead reframes modality uncertainty as a computation allocation problem rather than a data imputation problem~\cite{fedus2022switch,gao2024enhanced}. Closest to our setting, Flex-MoE~\cite{yun2024flex} assigns experts indexed by the observed modality combination, and SimMLM~\cite{li2025simmlm} gates per-modality experts against missing inputs; however, both route on discrete availability patterns, treating each modality as fully present or fully absent. DepM$^3$ differs in conditioning its routing on presence scores and in applying presence-conditioned routing at two stages, before and after fusion. A diversity-regularized multi-encoder ensemble further hedges against missing patterns that any single routing path imperfectly handles.

\subsection{Temporal Modeling in Depression Detection}
Depression-related signals are temporally diffuse, accumulating over extended periods rather than appearing as isolated events~\cite{sobin1997psychomotor}. Attention-based architectures scale poorly to such long temporal contexts owing to their quadratic complexity~\cite{tay2022efficient}, whereas recently proposed SSMs, including selective architectures such as Mamba, achieve strong long-sequence performance with linear complexity~\cite{gu2022efficiently,gu2023mamba}. Recently, DepMamba~\cite{yedepmamba} applied selective SSMs to audio-visual depression detection, demonstrating the capacity of state-space modeling for long behavioral sequences; however, it assumes complete bimodal inputs and a fixed fusion path. Thus, the robust extension of SSMs to trimodal, modality-uncertain settings remains unexplored. DepM$^3$ fills this gap by combining presence-conditioned expert routing with linear-time sequence modeling in a formulation that extends naturally to user-level longitudinal evaluation.

\section{Method}
\label{sec:method}
We introduce DepM$^3$, a modality-agnostic framework for multimodal depression detection that operates robustly in heterogeneous and incomplete modality settings. Given multimodal audio, visual, and text input, our goal is to detect whether a post or user is in a high-risk depression state, regardless of which subset of modalities is available for use. Figure~\ref{fig:overview} provides an overview of our proposed architecture.

DepM$^3$ builds upon DepMamba~\cite{yedepmamba}, a Mamba-based~\cite{gu2023mamba} architecture that processes bimodal inputs through a Collaborative SSM (CoSSM) with a shared state transition matrix, followed by an Enhanced SSM (EnSSM) for temporal modeling. We extend this pipeline with the following modifications:
\begin{itemize}
    \item \textbf{TriModal CoSSM}: extension of the bimodal CoSSM proposed in DepMamba to three modalities.
    \item \textbf{Modality-aware MoE}: FiLM-conditioned expert routing for modality-specific feature adaptation prior to fusion.
    \item \textbf{Post-CoSSM MoE}: modality-aware expert routing in EnSSM for conditional computation on fused features.
    \item \textbf{Multi-encoder Ensemble}: diversity-aware fusion of independent encoders for improved robustness.
\end{itemize}

\subsection{Input Projection and Missing Modality Handling}
\label{sec:input_proj}
Given raw multimodal features $\mathbf{X}^a \in \mathbb{R}^{T \times D_a}$, $\mathbf{X}^v \in \mathbb{R}^{T \times D_v}$, and $\mathbf{X}^t \in \mathbb{R}^{T \times D_t}$ for audio, visual, and text modalities, respectively, we first detect and handle missing modalities before the projection.

Rather than using zero-vectors as static placeholders for missing modalities, which provide no learnable signal and can distort downstream cross-modal interactions, we adopt learnable missing modality embeddings. For each modality $m \in \{a, v, t\}$, we define a learnable parameter $\mathbf{e}_{\text{miss}}^{(m)} \in \mathbb{R}^{D_m}$ initialized from $\mathcal{N}(0, 0.02^2)$. At each time step $\tau$, we detect the missing features via the $\ell_1$-norm and replace them as follows:
\begin{equation}
    \tilde{\mathbf{x}}_\tau^{(m)} = \begin{cases}
        \mathbf{e}_{\text{miss}}^{(m)} & \text{if } \|\mathbf{x}_\tau^{(m)}\|_1 = 0 \\
        \mathbf{x}_\tau^{(m)} & \text{otherwise}
    \end{cases}
\end{equation}

The $\ell_1$-based rule detects absent streams, which are zero-encoded in the benchmarks; it is not intended to detect non-zero corruptions, such as acoustic noise or partial occlusion. Robustness to such corruptions is instead handled by the Post-CoSSM gate and is evaluated explicitly under visual masking and additive noise conditions in the extended version.

The learnable embeddings are optimized end-to-end, enabling the model to learn meaningful representations for absent modalities through gradient signals from the cross-modal interaction in the CoSSM and the classification objective. Additionally, we compute a sample-level missing flag $f_{\text{miss}}^{(m)} = \mathbb{1}[\forall \tau: \|\mathbf{x}_\tau^{(m)}\|_1 = 0]$ indicating whether modality $m$ is entirely absent, which is used by the subsequent FiLM MoE gating network.

\paragraph{Modality Dropout}
To further enhance the robustness against missing modalities at the test time, we employ modality dropout during training. With probability $p_{\text{drop}}$, each modality is independently replaced with its corresponding missing modality embedding. To avoid extreme cases in which all modalities are dropped simultaneously, we enforce a minimum of one active modality. The corresponding missing flags are updated accordingly to ensure consistency with downstream FiLM MoE gating.

Each modality is then projected into a common latent space of dimension $D$ using point-wise 1D convolutions as follows:
\begin{equation}
    \mathbf{H}_0^m = \text{Conv1D}(\tilde{\mathbf{X}}^m), \quad m \in \{a, v, t\}
\end{equation}

\subsection{Modality-aware MoE}
\label{sec:film_moe}
Prior to cross-modal fusion, we apply a FiLM-based Modality-aware MoE that independently transforms the projected features of each modality. Each expert adopts Feature-wise Linear Modulation (FiLM)~\cite{perez2018film}, conditioning on a modality embedding through learned affine parameters $\gamma$ and $\beta$. This design embeds modality conditioning inside every expert rather than delegating it solely to the gating weights, ensuring that each activated expert produces genuinely modality-specific transformations, regardless of the routing outcome. The affine structure also provides an explicit mechanism for handling missing modalities: $\gamma$ can suppress dimensions carrying no real signal, whereas $\beta$ introduces a modality-dependent correction to adapt behavior based on modality availability. Compared with heavier alternatives such as cross-attention, FiLM achieves this conditional computation with minimal additional parameters.

\subsubsection{FiLM Expert Networks}
Each expert $i \in \{1, \ldots, K_{\text{pre}}\}$ applies FiLM conditioned on modality embedding $\mathbf{e}_m$:
\begin{equation}
    \begin{gathered}
        \gamma_i = 2 \cdot \sigma(W_\gamma^{(i)} \mathbf{e}_m), \quad
        \beta_i = W_\beta^{(i)} \mathbf{e}_m \\
        \text{FiLM}_i(\mathbf{x}, \mathbf{e}_m) = W_2 \left(\gamma_i \odot \text{GELU}(W_1 \mathbf{x}) + \beta_i \right)
    \end{gathered}
\end{equation}
where $\sigma$ denotes sigmoid function. The scaling factor of 2 ensures $\gamma_i \in (0, 2)$, centering around 1 for near-identity initialization. The FiLM parameters are initialized to zero, such that each expert initially acts as an identity-like transformation.

\subsubsection{Gating with Modality Identity and Missing Flag}
The gating network routes each modality's features to the most suitable experts based on three sources of information:
\begin{equation}
    \mathbf{g}_{\text{input}} = [\bar{\mathbf{x}}^{(m)} \| \mathbf{e}_m \| f_{\text{miss}}^{(m)}] \in \mathbb{R}^{2D+1}
\end{equation}
where $\bar{\mathbf{x}}^{(m)}$ is the temporal mean of modality $m$'s projected features, $\mathbf{e}_m \in \mathbb{R}^D$ is the learnable modality embedding from $\text{Embedding}(3, D)$ indexed by modality type, and $f_{\text{miss}}^{(m)} \in \{0, 1\}$ is the missing flag. By incorporating the missing flag, the module learns to adjust its routing behavior when a modality is absent, activating experts specializing in compensating for missing information. Note that the gating input also contains the continuous feature summary $\bar{\mathbf{x}}^{(m)}$, so routing varies with the content within the same missing pattern rather than collapsing to a lookup over discrete flags. We empirically verify this in the routing analysis.

The gate produces top-$k_{\text{pre}}$ sparse routing weights, and the output is a weighted combination of the selected experts with a residual connection:
\begin{equation}
    \mathbf{H}^m = \text{LN}\left(\mathbf{H}_0^m + \sum_{i \in \mathcal{S}} \tilde{g}_i \cdot \text{FiLM}_i(\mathbf{H}_0^m, \mathbf{e}_m)\right)
\end{equation}
where $\mathcal{S} = \text{TopK}(\mathbf{g}, k_{\text{pre}})$, $\tilde{g}_i$ are the renormalized gating weights, and $\mathbf{e}_m$ is the modality embedding.

The modulated features $\mathbf{H}^m$ are then passed into the TriModal CoSSM, which enables cross-modal information exchange by sharing the state transition matrix $\mathbf{A}$ across all modalities while computing the remaining SSM parameters ($\mathbf{B}$, $\mathbf{C}$, $\Delta$) dynamically from each input as follows:
\begin{equation}
    \mathbf{H}_{\text{fused}} = [\mathbf{H}^a; \mathbf{H}^v; \mathbf{H}^t] \in \mathbb{R}^{T \times 3D}
\end{equation}

\subsection{Post-CoSSM MoE}
\label{sec:post_moe}
The fused features $\mathbf{H}_{\text{fused}}$ are processed by EnSSM layers, each consisting of a CNN for local feature extraction and a bidirectional Mamba for sequence modeling. We augment each EnSSM layer with a post-CoSSM MoE that performs adaptive expert routing on concatenated trimodal features.

\subsubsection{Gating with Modality Presence Scores}
Unlike the standard MoE, which routes based solely on input features, our gating mechanism explicitly incorporates modality presence information. Let $\mathbf{H}_{\text{fused}}^m \in \mathbb{R}^{T \times D}$ denote the modality-$m$ slice of the concatenated fused features $\mathbf{H}_{\text{fused}}$. For each modality $m \in \{a, v, t\}$, we compute a presence score that indicates its availability:
\begin{equation}
    o_m = \sigma\left(W_m^{\text{det}} \cdot \text{AvgPool}(\mathbf{H}_{\text{fused}}^m)\right)
\end{equation}
where $\sigma$ is the sigmoid function and $o_m \in [0, 1]$ indicates the availability of modality $m$. When a modality is missing, we set $o_m = 0$.
The gating logits are computed by combining the EnSSM feature representation with modality scores as follows:
\begin{equation}
    \mathbf{g} = W_g \cdot [\bar{\mathbf{h}}; o_a; o_v; o_t]
\end{equation}
where $\bar{\mathbf{h}} = \text{AvgPool}(\mathbf{H}')$ is the average-pooled feature from the BiMamba layer (\textit{i.e.}, $\mathbf{H}' = \text{BiMamba}(\text{CNN}(\mathbf{H}_{\text{fused}}))$), and $[\cdot;\cdot]$ denotes concatenation.

\paragraph{Sparse Top-$k$ Selection} To maintain computational efficiency while preserving the model capacity, we activate only the top-$k$ experts ($\mathcal{T} = \text{TopK}(\mathbf{g}, k_{\text{post}})$) with the highest gating scores:
\begin{equation}
    \tilde{g}_i = \begin{cases}
        \frac{\exp(g_i / \tau_{\text{gate}})}{\sum_{j \in \mathcal{T}} \exp(g_j / \tau_{\text{gate}})} & \text{if } i \in \mathcal{T} \\
        0 & \text{otherwise}
    \end{cases}
\end{equation}
where $\tau_{\text{gate}}$ is the temperature parameter controlling the sharpness of expert selection.

The final MoE output is a weighted combination of the selected expert outputs as follows:
\begin{equation}
    \mathbf{H}_{\text{out}} = \sum_{i \in \mathcal{T}} \tilde{g}_i \cdot \text{Expert}_i(\mathbf{H}')
\end{equation}
where $\mathbf{H}'$ is the BiMamba output before MoE application.

\subsubsection{Load Balancing Loss}
To prevent expert collapse, where only a few experts dominate all routing decisions, we adopt a load balancing auxiliary loss. The loss is computed on the dense gate probabilities before top-$k$ selection. Let $\pi_i^{(b)}$ denote the probability of expert $i$ for sample $b$ and $p_i$ its batch average
\begin{equation}
    \pi_i^{(b)} = \frac{\exp(g_i^{(b)})}{\sum_{j=1}^{K} \exp(g_j^{(b)})}, \quad p_i = \frac{1}{B} \sum_{b=1}^{B} \pi_i^{(b)}
\end{equation}
where $K$ is the number of experts and $B$ is the batch size. We encourage uniform expert utilization through a combined loss function:
\begin{equation}
    \mathcal{L}_{\text{balance}} = \text{KL}(\mathbf{p} \,\|\, \mathbf{u}) + \lambda_{\text{var}} \cdot \frac{\text{Var}(\mathbf{p})}{(1/K)^2}
\end{equation}
where $\mathbf{u}$ is the uniform distribution and $\lambda_{\text{var}}=0.5$ balances the variance penalty.

\subsection{Multi-encoder Ensemble}
\label{sec:ensemble}
Although MoE provides adaptive computation within a single encoder, we further enhance its robustness using a multi-encoder ensemble approach. We instantiate $N$ independent encoders, each containing the full pipeline of the backbone network (CoSSM + EnSSM) and MoE layers:
\begin{equation}
    \mathbf{Z}_n = \text{Encoder}_n(\mathbf{X}), \quad \mathbf{z}_n = \text{Pool}(\mathbf{Z}_n), \quad n \in \{1, \ldots, N\}
\end{equation}
where $\mathbf{Z}_n \in \mathbb{R}^{T \times D}$ is the sequence output and $\mathbf{z}_n \in \mathbb{R}^{D}$ is the pooled representation from encoder $n$. Each encoder has its own set of parameters, including separate MoE experts and gating networks.

\subsubsection{Diversity Loss}
To prevent the encoders from collapsing to identical solutions, we introduce a diversity loss that encourages different encoders to learn distinct representations:
\begin{equation}
    \mathcal{L}_{\text{diversity}} = \frac{1}{N(N-1)/2} \sum_{i=1}^{N} \sum_{j=i+1}^{N} \text{CosSim}(\mathbf{z}_i, \mathbf{z}_j)
\end{equation}
where $\text{CosSim}$ denotes cosine similarity. Minimizing this loss prevents the encoders from producing redundant representations. Because cosine similarity is insensitive to vector magnitude, we treat this term as a regularizer against representational redundancy rather than a guarantee of semantic complementarity.

\subsubsection{Ensemble Fusion}
We adopt a late ensemble strategy in which each encoder maintains its own classifier and the predictions are combined at the logit level. Each encoder $n$ produces a logit $\hat{y}_n = W_n^{(c)} \cdot \text{Dropout}(\text{LN}(\mathbf{z}_n))$, and the final prediction is obtained through attention-based fusion as follows:
\begin{equation}
    \hat{y} = \sum_{n=1}^{N} w_n \cdot \hat{y}_n, \quad \mathbf{w} = \text{Softmax}(\text{Attn}(\hat{\mathbf{y}}))
\end{equation}

\subsection{Training Objective}
\label{sec:training}
For classification, we use the binary cross-entropy loss $\mathcal{L}_{\text{cls}}$. The total training objective combines the classification loss with auxiliary losses for load balancing and diversity as follows:
\begin{equation}
    \mathcal{L}_{\text{total}} = \mathcal{L}_{\text{cls}} + \alpha_{\text{pre}} \mathcal{L}_{\text{balance}}^{\text{pre}} + \alpha_{\text{post}} \mathcal{L}_{\text{balance}}^{\text{post}} + \beta \, \mathcal{L}_{\text{diversity}}
\end{equation}
where $\alpha_{\text{pre}}$ and $\alpha_{\text{post}}$ weight the balancing losses of the two MoE stages, and $\beta$ weights the diversity loss.

\subsection{Extension to User-Level Detection}
\label{sec:user_level}
For user-level depression detection, where each user sample consists of multiple videos over time, we extend DepM$^3$ with a hierarchical two-level architecture. At the first level, each video $j$ for user $i$ is processed by the post-level DepM$^3$ encoder to extract a video-level representation. Given $N_i$ videos per user (padded to $N_{\max}$ with a binary mask), we average across ensemble encoders to produce a single representation per video, which is then projected to dimension $D_{\text{agg}}$ via a linear layer with layer normalization and GELU activation. In MUD3, where text transcripts are unavailable, the text modality is zero-padded, which automatically activates a learnable missing text embedding in each encoder. At the second level, we employ BiMamba as the user aggregator. The projected video sequence is processed by BiMamba, and the user representation is obtained via masked mean pooling as follows:
\begin{equation}
    \mathbf{u}_i = \frac{\sum_{j=1}^{N_{\max}} m_{ij} \cdot \text{BiMamba}(\mathbf{r}_{i1}, \ldots, \mathbf{r}_{iN_{\max}})_j}{\sum_{j=1}^{N_{\max}} m_{ij}}
\end{equation}
where $m_{ij} \in \{0, 1\}$ indicates whether video $j$ is a valid (non-padded) observation or not. The user representation is then passed through the classification head for the final prediction.

\section{Experiments}
\label{sec:experiments}

We evaluate DepM$^3$ on multiple depression-detection benchmarks to demonstrate its effectiveness across different evaluation granularities and modality configurations.

\subsection{Experiment Settings}
\label{sec:exp_settings}
\paragraph{Implementation Details} DepM$^3$ uses the DepMamba backbone with TriModal CoSSM ($D=256$), a Pre-CoSSM FiLM MoE with 4 experts (top-2), a Post-CoSSM MoE with 6 experts (top-2), and an $N=3$ encoder ensemble with attention-based late fusion ($\alpha_{\text{pre}}=\alpha_{\text{post}}=0.01$, $\beta=0.01$). All experiments are conducted on RTX PRO 6000 GPUs. Full implementation details are in the extended version.

\subsection{Datasets}
\label{sec:datasets}

We evaluate on four benchmarks spanning three settings: D-Vlog~\cite{yoon2022d} and LMVD~\cite{he2025lmvd}, post-level datasets collected from in-the-wild social media vlogs; MUD3~\cite{wang2025beyond}, a user-level longitudinal benchmark with up to 50 videos per user; and DAIC-WoZ~\cite{gratch2014distress}, a clinical interview corpus with natively transcribed text. The four benchmarks differ in modality availability, with text naturally missing for part of D-Vlog, unavailable for LMVD and MUD3, and fully observed in DAIC-WoZ; thus, they collectively realize the modality-availability spectrum that our framework targets. Table~\ref{tab:dataset_stats_post} summarizes the statistics; further details are in the extended version.

\begin{table}[ht]
    \centering
    \small
    \begin{tabular}{l|l|ccc|c}
    \toprule
    Level & Dataset & Train & Valid & Test & Text \\
    \midrule
    \multirow{2}{*}{Post} & D-Vlog  & 647 & 102 & 212  &  334\\
    &LMVD    & 1458 & 182 & 183   & 0 \\ \cmidrule{2-6}
    User&MUD3  & 520 & 65 & 66   & 0 \\ \cmidrule{2-6}
    Clinical& DAIC-WoZ  & 107 & 35 & 47   & 189 \\
    \bottomrule
    \end{tabular}
    \caption{Statistics of benchmark datasets. ``Text'' denotes the number of samples with transcripts available.}
    \label{tab:dataset_stats_post}
\end{table}

\paragraph{Baselines}
We compare DepM$^3$ with two groups of methods. The first comprises full-modality depression detection models: Depression Detector (DD)~\cite{yoon2022d}, TAMFN~\cite{zhou2022tamfn}, MDD-Net~\cite{haque2025mdd}, and DepMamba~\cite{yedepmamba}. The second comprises missing-modality-oriented MoE methods, Flex-MoE~\cite{yun2024flex} and SimMLM~\cite{li2025simmlm}; we retrain both baselines on the same features, splits, and training procedures as DepM$^3$. For user-level evaluation, all post-level methods, together with Transformer encoders, are combined with the same hierarchical user-level aggregation as DepM$^3$ to ensure a fair comparison.

\section{Results}
\label{sec:results}
We evaluate DepM$^3$ at two granularities: \textit{post-level}, predicting depression status from a single content, and \textit{user-level}, inferring it from a user's sequence of recordings over time. We report precision (P), recall (R), and F1-score (F1).

\subsection{Post-level Depression Detection}
\label{sec:post_level_results}
Table~\ref{tab:post_level_results_dvlog} presents a comparison between DepM$^3$ and the baselines on post-level depression detection benchmarks. On the D-Vlog dataset, DepM$^3$ improves the mean F1-score over the DepMamba baseline by 13.77 points, with gains in both precision and recall. This indicates that modality-aware expert routing successfully captures discriminative patterns for depression detection. On LMVD, which provides only audio and visual modalities, DepM$^3$ again improves the DepMamba backbone on all metrics (see the extended version).

\begin{table}[ht]
    \centering
    \small
    \begin{tabular}{l|ccc}
    \toprule
    Method & P & R & F1 \\
    \midrule
    DD$^\dagger$ & 65.40 & 65.57 & 63.50 \\
    TAMFN$^\dagger$ & 66.02 & 66.50 & 65.82 \\
    MDD-Net$^\dagger$ & 73.92 & 80.65 & 77.07 \\
    DepMamba & 71.49$\pm$2.59 & 72.09$\pm$5.88 & 71.64$\pm$1.94 \\
    Flex-MoE & \textbf{89.27$\pm$4.78} & 75.61$\pm$6.14 & 81.63$\pm$1.90 \\
    SimMLM & 84.66$\pm$4.38 & 79.94$\pm$2.04 & 82.20$\pm$2.60 \\
    \textbf{DepM$^3$ (Ours)} & 83.36$\pm$4.84 & \textbf{87.80$\pm$2.93} & \textbf{85.41$\pm$1.09} \\
    \bottomrule
    \end{tabular}
    \caption{Post-level results on D-Vlog. $\dagger$ denotes results from the original papers. Others are mean$\pm$std over three seeds.}
    \label{tab:post_level_results_dvlog}
\end{table}

\subsection{Clinical Interview Depression Detection}
\label{sec:daic_results}

Table~\ref{tab:daic_results} reports the results on DAIC-WoZ, which provides natively transcribed text from clinical interviews. This setting complements social media benchmarks in two ways: the text modality is genuinely observed not collected post hoc, and the recording condition follows a controlled clinical protocol.

\begin{table}[ht]
    \centering
    \small
    \begin{tabular}{l|ccc}
    \toprule
    Method & P & R & F1 \\
    \midrule
    DepMamba & 32.60$\pm$7.69 & 52.38$\pm$17.98 & 39.34$\pm$7.93 \\
    Flex-MoE & 30.41$\pm$0.88 & 82.14$\pm$25.25 & 43.88$\pm$2.86 \\
    SimMLM & 35.09$\pm$6.46 & 40.48$\pm$27.04 & 33.53$\pm$6.37 \\
    \textbf{DepM$^3$ (Ours)} & \textbf{35.22$\pm$4.75} & \textbf{90.48$\pm$4.12} & \textbf{50.60$\pm$5.14} \\
    
    \bottomrule
    \end{tabular}

    \caption{Results on DAIC-WoZ (mean$\pm$std over three seeds).}
    \label{tab:daic_results}
\end{table}

As shown in Table~\ref{tab:daic_results}, DepM$^3$ attains the best F1-score over all baselines. Notably, the baselines are unstable across seeds, with recall standard deviations between 17.98 and 27.04, whereas DepM$^3$ keeps a recall of 90.48 with a standard deviation of 4.12.

\subsection{User-level Depression Detection}
\label{sec:user_level_results}
To evaluate the performance of DepM$^3$ under user-level assessment scenarios, we conduct experiments on MUD3~\cite{wang2025beyond}, a large-scale multimodal longitudinal dataset containing audio-visual recordings from 651 users. Unlike post-level evaluation, which operates on individual video instances, this setting requires the model to aggregate evidence from multiple video recordings per user, reflecting how depression monitoring systems are deployed in practice. We apply the hierarchical modeling proposed in MUD3 across all baselines to ensure a fair comparison.

\begin{table}[ht]
    \centering
    \small
    \begin{tabular}{l|ccc}
    \toprule
    Method &P & R & F1 \\
    \midrule
    Transformer & 71.94$\pm$4.16 & 90.00$\pm$3.33 & 79.85$\pm$1.25  \\
    DD & 66.74$\pm$2.37 & 84.44$\pm$1.92 & 74.52$\pm$1.13 \\
    TAMFN & 74.13$\pm$4.06 & 85.56$\pm$1.92 & 79.42$\pm$3.17 \\
    DepMamba & 76.58$\pm$2.10 & 80.00$\pm$3.33 & 78.25$\pm$2.65 \\
    Flex-MoE & 45.36$\pm$0.17 & \textbf{97.78$\pm$3.85} & 61.96$\pm$0.94 \\
    SimMLM & 71.75$\pm$1.89 & 64.44$\pm$8.39 & 67.65$\pm$4.08 \\
    \textbf{DepM$^3$ (Ours)} & \textbf{78.51$\pm$6.49} & 82.22$\pm$5.09 & \textbf{80.05$\pm$1.09} \\    
    
    \bottomrule
    \end{tabular}
    \caption{Results on MUD3 (mean$\pm$std over three seeds).}
    \label{tab:user_mud3}
\end{table}

As shown in Table~\ref{tab:user_mud3}, DepM$^3$ achieves the best F1-score on MUD3. Flex-MoE and the Transformer baseline attain the highest recall but at a lower precision; Flex-MoE, in particular, classifies nearly every user as depressed, mirroring its degenerate high-recall, low-precision behavior on DAIC-WoZ, as its combination-indexed experts do not adapt to the aggregated multi-video setting. SimMLM avoids this collapse but trails the strongest baselines, indicating that per-modality gating alone does not capture the longitudinal structure exploited by the BiMamba aggregator. In contrast, DepM$^3$ attains the best balance, pairing a recall of 82.22\% with a precision of 78.51\%, and thus the highest F1.

\subsection{Ablation Study}
\label{sec:ablation}
\subsubsection{Component Analysis}
To validate the contribution of each proposed component, we conduct ablation experiments by removing individual modules from the full DepM$^3$ model.

\begin{table}[ht]
    \centering
    \small
    \begin{tabular}{l|ccc}
    \toprule
    Configuration &  P & R & F1 ($\Delta$) \\
    \midrule
    w/o Modality-aware MoE &\textbf{89.22}   & 73.98   & 80.89 (-3.93) \\
    w/o Post-CoSSM MoE     & 85.22           & 79.67   & 82.35 (-2.47) \\
    w/o Ensemble           & 82.17           & 86.18   & 84.13 (-0.69) \\
    \midrule
    \textbf{DepM$^3$ (Ours)}        & 81.34           &\textbf{88.62} & \textbf{84.82} \\
    \bottomrule
    \end{tabular}
    \caption{Component analysis on the D-Vlog dataset.}
    \label{tab:ablation_dvlog}
\end{table}

\paragraph{Analysis on D-Vlog dataset} As shown in Table~\ref{tab:ablation_dvlog}, all components contribute, with the largest degradation from removing the Modality-aware MoE and the smallest from removing the ensemble. Both MoE ablations raise precision but sharply reduce recall, indicating that presence-conditioned routing mainly recovers depression cases that a fixed computation path misses, whereas post-fusion routing refines, rather than replaces, the pre-fusion adaptation. The ensemble's small full-modality drop is consistent with its intended role of reducing prediction variance under uncertain missing patterns; therefore, its contribution appears primarily in the robustness evaluation below.

\begin{table}[t]
    \centering
    \small
    \begin{tabular}{ll|ccc}
    \toprule
    \multicolumn{2}{l}{Configuration} &  P & R & F1 ($\Delta$) \\
    \midrule
    \multirow{2}{*}{User Enc.} & BiGRU & 70.37 & 63.33 & 66.67 (-15.30) \\
                               & Transformer & 70.37 & 63.33 & 66.67 (-15.30) \\
    \midrule
    \multicolumn{2}{l|}{w/o Modality-aware MoE}  & 67.86 & 63.33& 65.52 (-16.45) \\
    \multicolumn{2}{l|}{w/o Post-CoSSM MoE}  & 71.88 & 76.67 & 74.19 (-7.78)  \\
    \multicolumn{2}{l|}{w/o Ensemble}  & 63.41 & \textbf{86.67} & 73.24 (-8.73)  \\
    \midrule
    \multicolumn{2}{l|}{\textbf{DepM$^3$ (Ours)}}  & \textbf{80.65} & 83.33 & \textbf{81.97} \\
    \bottomrule
    \end{tabular}
    \caption{Component analysis on the MUD3 dataset.}
    \label{tab:ablation_mud3}
\end{table}

\paragraph{Analysis on MUD3 dataset} As shown in Table~\ref{tab:ablation_mud3}, replacing the BiMamba user encoder with BiGRU or a Transformer causes substantial drops, confirming that bidirectional state-space modeling is well-suited to longitudinal dynamics across a user's video history. Among the proposed components, the Modality-aware MoE is again the most critical, followed by the ensemble and post-CoSSM MoE. Unlike on D-Vlog, removing the Modality-aware MoE degrades both precision and recall; since MUD3 provides only audio-visual features, modality-aware routing is especially critical here, where computation must adapt to the missing text flag. The ensemble ablation shifts the precision--recall balance sharply toward recall. Notably, all components exhibit considerably larger drops than D-Vlog, suggesting that errors in video-level processing compound through temporal aggregation, making each module more critical in the user-level setting.

\begin{figure*}[ht]
    \centering
    \includegraphics[width=0.90\linewidth]{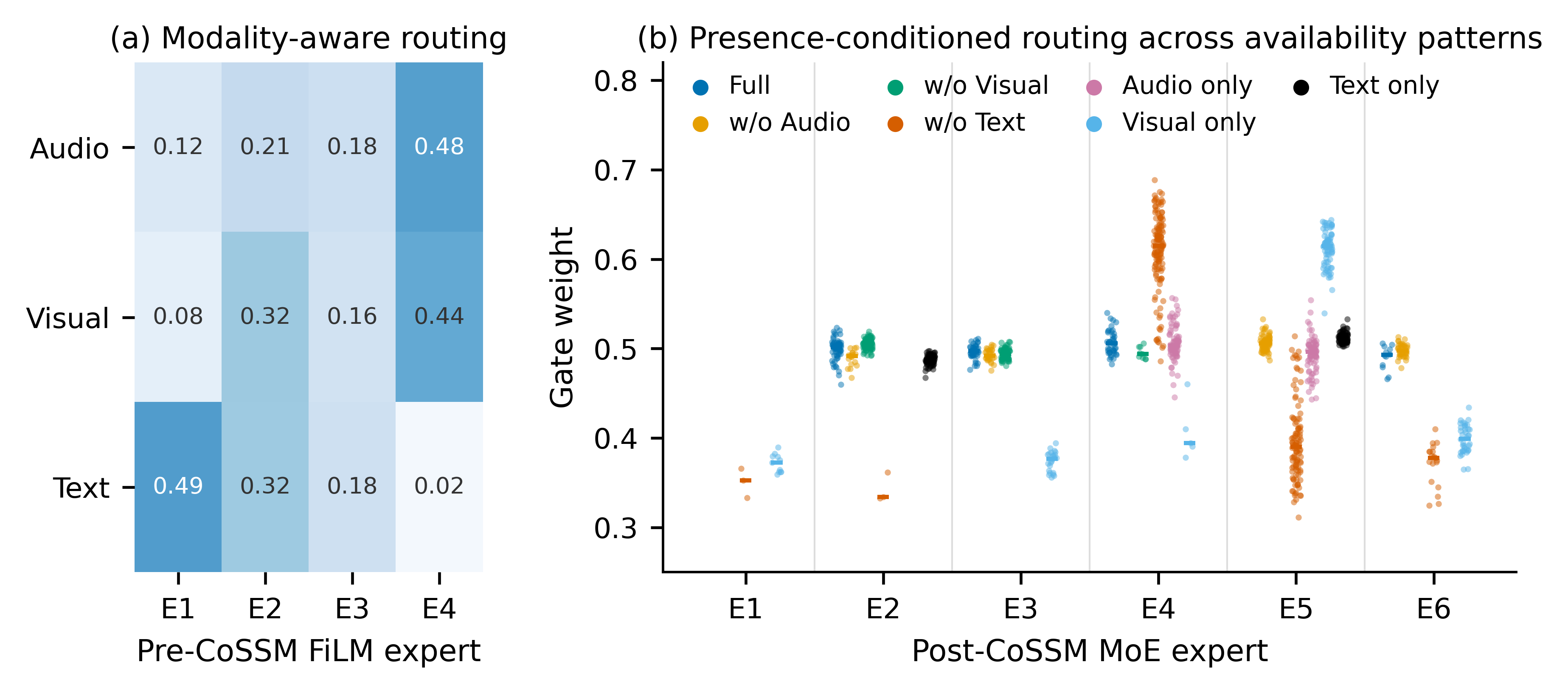}
    \caption{Expert routing in the two MoE stages on D-Vlog. (a) Mean gate weights of the Modality-aware MoE per modality. (b) Sample-wise Post-CoSSM MoE gate weights under the seven availability conditions; each dot is one sample's weight for one of its top-2 experts, and bars mark medians. }
    \label{fig:routing}
\end{figure*}

\begin{table}[ht]
    \centering
    \small
    \begin{tabular}{l|ccc}
    \toprule
    Condition & Flex-MoE & SimMLM & \textbf{DepM$^3$} \\
    \midrule
    Full (A+V+T) & 79.44 & 79.67 & \textbf{84.82} \\
    \midrule
    w/o Audio & 79.25 & 76.92 & \textbf{81.82} \\
    w/o Visual & 77.61 & \textbf{79.67} & 74.55 \\
    w/o Text & 22.07 & 60.38 & \textbf{61.68} \\
    Audio only & 0.00 & 60.38 & \textbf{74.16} \\
    Visual only & 18.44 & 27.85 & \textbf{32.26} \\
    Text only$^\dagger$ & \textbf{77.61} & \textbf{77.61} & 75.45 \\
    \midrule
    Average & 39.47 & 61.04 & \textbf{64.89} \\
    \bottomrule
    \end{tabular}
    \caption{F1-scores with missing modalities on D-Vlog. $^\dagger$In this condition, 134 of 212 test samples have no observed modality, so it is excluded from the average.}
    \label{tab:missing_baseline}
\end{table}

\subsubsection{Missing Modality Robustness}
A key advantage of DepM$^3$ is its ability to handle missing modalities gracefully using the modality-aware MoE mechanism. To  evaluate this capability, we assess the performance under all possible modality ablation conditions, including single-modality removal and unimodal-only settings. We compare against Flex-MoE and SimMLM. Table~\ref{tab:missing_baseline} presents a comparison on D-Vlog.

Flex-MoE leans almost entirely on text: removing it collapses performance, and the audio-only condition fails outright, indicating that combination-indexed experts do not transfer to configurations dominated by the weaker modalities. SimMLM is completely insensitive to visual removal, revealing a gating that bypasses rather than exploits visual features. Its apparent robustness thus partly reflects the under-utilization of the input, and it likewise gives up much of the standalone acoustic capacity. DepM$^3$ remains competitive across the entire availability lattice and attains the best average over the five missing conditions.

\subsubsection{Modality-aware Expert Routing Analysis}
To verify whether the MoE learns modality-specific computation paths, we analyze the expert routing distributions across different modalities. The two stages play complementary roles: the Modality-aware MoE assigns each modality to a distinct expert subset (Figure~\ref{fig:routing}a), whereas the post-fusion stage reallocates computation according to which modalities actually contributed, recruiting different expert sets per availability pattern with weights that vary across samples (Figure~\ref{fig:routing}b). The most frequent top-2 pair covers only 38.5\% of samples under the full condition (80.6\% under text absence), whereas a pattern-level lookup would yield 100\%, confirming that routing is content-dependent. All three streams are always processed, so this routing changes which experts are used and does not reduce the executed computation. The appendix of the extended version provides further analyses, covering robustness to visual masking and audio noise, hyperparameter sensitivity, the effect of user observation length, computational efficiency, and visualization of the embedding space.

\section{Conclusion}
We propose DepM$^3$, a modality-agnostic framework that unifies modality-aware computation with temporal modeling for depression detection. By coupling a presence-conditioned two-stage MoE with a diversity-regularized multi-encoder ensemble on a Mamba backbone, DepM$^3$ adapts both fusion and computation to whichever modality subset is available. Experiments on post-, user-level, and clinical benchmarks show that DepM$^3$ achieves the best F1-score on three of four benchmarks and remains competitive with dataset-specific methods on LMVD, while robustness analyses under global removal, visual masking, and audio noise corruption confirm graceful degradation. These results underscore the value of treating modality presence as a first-class routing signal for reliable depression screening under real-world deployment conditions. Future work will explore explicit cross-modal alignment, end-to-end feature learning for cross-domain generalization, and more interpretable expert specialization.

\section*{Acknowledgements}
This work was supported by the National Research Foundation of Korea (NRF) grant funded by the Korea government (MSIT; RS-2026-25617165). This research was also supported by the MSIT (Ministry of Science and ICT), Korea, under the ICAN (ICT Challenge and Advanced Network of HRD) support program (RS-2023-00259497), and the ITRC (Information Technology Research Center) support program (RS-2024-00436936) supervised by the IITP (Institute of Information \& communications Technology Planning \& Evaluation).

\bibliography{aaai2027}

\clearpage

\appendix
\setcounter{secnumdepth}{2}

\section{Implementation Details}
\label{sec:app_implementation}

We adopt the DepMamba~\cite{yedepmamba} architecture as our base architecture with TriModal CoSSM for cross-modal interaction, using a common projection dimension of $D=256$ and output sizes $[256, 64]$. For the Pre-CoSSM FiLM MoE module, we configure four modality-aware expert networks with top-$k_{\text{pre}} = 2$ sparse activation. For the Post-CoSSM MoE module, we use six expert networks with top-$k_{\text{post}} = 2$ and a hidden dimension of 1024. The load balancing loss weights are set to $\alpha_{\text{pre}} = \alpha_{\text{post}} = 0.01$. The multi-encoder ensemble consists of $N = 3$ independent encoders with attention-based late fusion, and the diversity loss weight is set to $\beta = 0.01$. For user-level experiments, we employ a BiMamba with hidden dimension $D_{\text{agg}} = 128$ and 2 layers as the user aggregator. We train all models using the AdamW optimizer with an initial learning rate of $3e{-}5$, weight decay of 0.01, and batch size of 4, for 120 epochs with a cosine annealing learning rate scheduler.

\section{Dataset Details}
\label{sec:dataset_details}

\subsection{Post-level Datasets}
We conduct extensive experiments on two audio-visual depression detection datasets: D-Vlog~\cite{yoon2022d} and LMVD~\cite{he2025lmvd}. Both datasets are collected from real-world vlog videos published on social media platforms (\textit{e.g.}, YouTube and TikTok). D-Vlog is a large-scale audio-visual dataset collected from YouTube vlogs with a self-reported depression status. The dataset contains 961 videos, with 555 videos labeled as depression and 406 as non-depression. Facial landmarks are extracted as visual features using dlib~\cite{king2009dlib}. For audio features, the dataset employs OpenSMILE~\cite{eyben2010opensmile} to extract low-level descriptors. We follow the standard data split of 70\%/15\%/15\% for the training/validation/test sets. Because the original dataset only provides audio and visual modalities, we additionally incorporate the text modality, and text could not be obtained for all samples. We apply learnable embedding vectors to robustly handle this missing modality scenario.

The LMVD~\cite{he2025lmvd} is a professionally annotated audio-visual dataset designed for depression assessment, collected from various vlogs on social media platforms. They extract facial landmarks, eye gaze, head pose, and facial action units as visual features. For audio features, they adopt 128-dim.\ VGGish~\cite{abu2016youtube} features. We use the 80\%/10\%/10\% train/validation/test split as specified. As the original data sources are not accessible, the text modality cannot be obtained for this dataset. To maintain a consistent trimodal framework, we replace all text inputs with learnable embedding vectors.

\subsection{User-level Dataset}
For the user level, we utilize MUD3~\cite{wang2025beyond}, a large-scale longitudinal audio-visual dataset designed for user-level depression detection. MUD3 consists of 651 users, each associated with multiple videos from social media platforms. The dataset provides 136-dimensional visual features and 25-dimensional acoustic features per frame. The number of videos per user varies and is capped at 50. Since text transcripts are unavailable for MUD3, the text modality is zero-padded across all samples, which automatically activates the learnable missing text embedding in each encoder.

\subsection{Clinical Interview Dataset}
To evaluate generalization beyond social media vlogs and to include a benchmark with natively available text, we additionally evaluate on DAIC-WoZ~\cite{gratch2014distress}, a clinical interview corpus with 189 participants under the AVEC 2017~\cite{ringeval2017avec} split (107 train / 35 validation / 47 test). We use 74-dimensional COVAREP~\cite{degottex2014covarep} acoustic features, 136-dimensional facial landmark features, and BERT embeddings of participant utterances as the text modality.

\section{Post-level Results on LMVD}
\label{sec:app_lmvd}

\begin{table}[h]
    \centering
    \small
    \begin{tabular}{l|l|ccc}
    \toprule
    Dataset & Method & P & R & F1 \\
    \midrule
    \multirow{3}{*}{LMVD}
    & MDDformer & \textbf{77.02}  & 76.88 & \textbf{76.85}\\
    & DepMamba& 70.18 & 76.56 & 73.20\\
    & \textbf{DepM$^3$ (Ours)} & 73.20 & \textbf{78.02} & 75.53 \\
    \bottomrule
    \end{tabular}
    \caption{Post-level depression detection results on the LMVD dataset. P, R, and F1 represent Precision, Recall, and F1-score, respectively.}
    \label{tab:post_level_results_lmvd}
\end{table}

Table~\ref{tab:post_level_results_lmvd} compares DepM$^3$ with the baselines on LMVD, which provides only audio and visual modalities. DepM$^3$ improves on all three metrics over the DepMamba backbone, confirming that the MoE and ensemble components remain effective in the absence of the text modality. Compared with MDDformer, the method introduced together with the dataset, DepM$^3$ trades some precision for a higher recall (78.02 vs.\ 76.88) --- a favorable property in screening scenarios, where missing a depression case carries greater risk than a false alarm~\cite{leon1999diagnostic,fekadu2022under} --- and remains within 1.3 F1 points overall.

\section{Robustness to Local Corruption}
\label{sec:local_corruption}
Global modality removal does not cover the localized corruptions that are common in real multimedia streams. Therefore, we evaluate two corruption types matched to how each modality typically degrades in the wild: contiguous frame-level occlusion of the visual stream and additive Gaussian noise on the acoustic stream, applied at inference time on D-Vlog. To report robustness conservatively, each corruption is drawn 20 times, and we report the worst-case F1 over the draws.

\begin{table}[ht]
    \centering
    \setlength{\tabcolsep}{1mm}
    \small
    \begin{tabular}{l|ccccc|cc}
    \toprule
     & \multicolumn{5}{c|}{Visual occlusion} & \multicolumn{2}{c}{Acoustic noise} \\
    Method & 10\% & 30\% & 50\% & 70\% & 90\% & $\sigma$=0.5 & $\sigma$=1.0 \\
    \midrule
    SimMLM & 79.67 & 79.67 & 79.67 & \textbf{79.67} & \textbf{79.67 }& 76.86 & 76.08 \\
    \textbf{DepM$^3$}& \textbf{82.93} & \textbf{83.70} & \textbf{80.14} & 78.91 & 78.67 & \textbf{83.14} & \textbf{82.81} \\
    \bottomrule
    \end{tabular}
    \caption{F1-scores under local corruption and noise on D-Vlog. Visual occlusion zeroes a contiguous segment covering the given ratio of frames; acoustic noise adds Gaussian perturbation of the given scale. All results use the same checkpoint as Table~\ref{tab:missing_baseline}}
    \label{tab:local_corruption}
\end{table}

As shown in Table~\ref{tab:local_corruption}, DepM$^3$ degrades gracefully under both corruption types. Occluding up to 30\% of the visual frames costs at most approximately two points even in the worst case, and performance declines smoothly thereafter, remaining above the fully visual-removed result (74.55 in Table~\ref{tab:missing_baseline}) even when 90\% of the frames are occluded. Acoustic noise is absorbed almost entirely, costing approximately two points at a larger noise scale, where SimMLM lost more than three. SimMLM's visual columns are perfectly flat with zero variance across all 20 draws, echoing the global-removal result, where its score is unchanged without the visual stream: the invariance reflects a gating that bypasses visual features rather than genuine robustness. These conditions also probe a limitation of the $\ell_1$-based absence detection, because occluded segments and noisy inputs remain non-zero and cannot be flagged as missing. Performance is nevertheless maintained because the Post-CoSSM gate absorbs such degradations by adjusting expert selection at inference time.

\section{Hyperparameter Sensitivity}
\label{sec:hp_sensitivity}
Across all five factors in Table~\ref{tab:hp_sensitivity}, F1 varies within a 2.7-point band whose extremes overlap within one standard deviation of each other, indicating that DepM$^3$ is not sensitive to the exact number of experts, top-$k$ selection, gate temperature, or auxiliary loss weights. The settings adopted in the main results (bold) perform best in every row, but only by small margins. 

\begin{table}[ht]
    \centering
    \small
    \setlength{\tabcolsep}{0.5mm}
    \begin{tabular}{l|ccc}
    \toprule
    Factor & \multicolumn{3}{c}{Setting} \\
    \midrule
    \multirow{2}{*}{$\alpha$ (balance)} & 0.001 & \textbf{0.01} & 0.1 \\
     & 81.97$\pm$0.75 & \textbf{82.88$\pm$1.37} & 81.63$\pm$1.33 \\
    \midrule
    \multirow{2}{*}{$\beta$ (diversity)} & 0.001 & \textbf{0.01} & 0.1 \\
     & 81.17$\pm$0.49 & \textbf{82.36$\pm$0.87} & 80.66$\pm$1.61 \\
    \midrule
    \multirow{2}{*}{Pre-CoSSM experts $K_{\text{pre}}$} & \textbf{4} & 5 & 6 \\
     & \textbf{83.08$\pm$1.86} & 83.04$\pm$2.31 & 81.86$\pm$1.08 \\
    \midrule
    \multirow{2}{*}{Post-CoSSM experts/top-$k$} & \textbf{6/2} & 6/3 & 8/3 \\
     & \textbf{83.31$\pm$1.60} & 82.88$\pm$1.37 & 80.73$\pm$0.63 \\
    \midrule
    \multirow{2}{*}{$\tau_{\text{gate}}$ (temperature)} & 0.5 & \textbf{1.0} & 2.0 \\
     & 82.90$\pm$0.71 & \textbf{83.34$\pm$2.03} & 82.39$\pm$1.23 \\     
    \bottomrule
    \end{tabular}
    \caption{Sensitivity of DepM$^3$ to MoE hyperparameters on D-Vlog (F1, mean$\pm$std over three seeds). Each factor is varied within a single-encoder configuration to isolate the effect of routing hyperparameters from the ensemble ($\beta$ and $\tau_{\text{gate}}$ are varied within the full three-encoder model).}
    \label{tab:hp_sensitivity}
\end{table}

\section{Effect of Observation Length of User Data}
\label{sec:app_obs_length}

\begin{figure}[ht]
    \centering
    \includegraphics[width=\columnwidth]{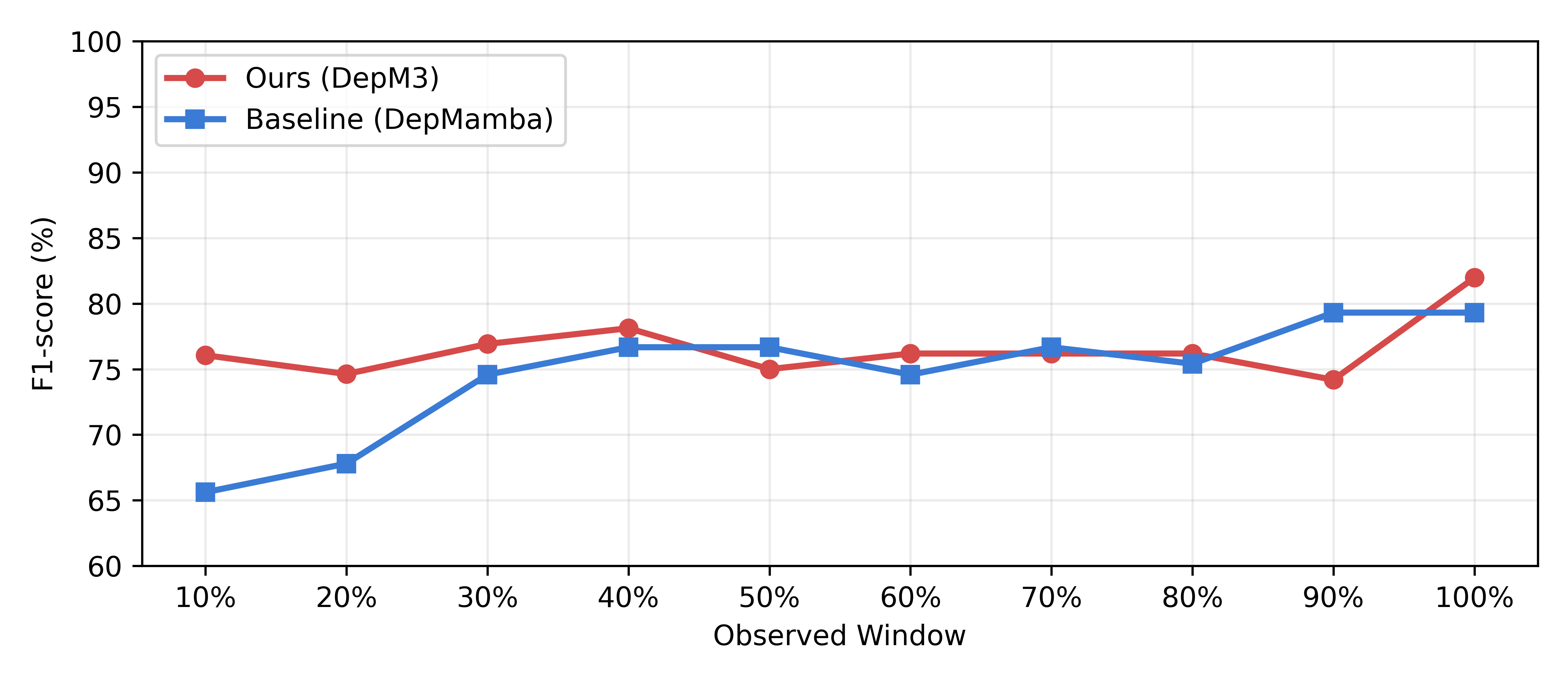}
    \caption{F1-score comparison between DepM$^3$ and DepMamba across observed window ratios on MUD3.}
    \label{fig:temporal}
\end{figure}

We evaluate how detection performance changes as the proportion of each user's video sequence increases from 10\% to 100\% on MUD3. Figure~\ref{fig:temporal} compares DepM$^3$ and DepMamba across observed windows. The gap is largest in the early observation regime: with only 10--20\% of a user's sequence, DepM$^3$ already reaches roughly 75--76\% F1, whereas DepMamba starts near 65\% and needs 30--40\% of the sequence to catch up. Beyond this point, the two methods track each other closely, with DepM$^3$ matching or exceeding the baseline in most windows. Notably, neither model improves monotonically with longer observations, suggesting that additional recordings do not straightforwardly add discriminative evidence, in line with clinical findings that depressive symptom profiles shift over time rather than remaining static~\cite{nemesure2024depressive, shen2025dynamic}. The practical implication is that DepM$^3$ is well suited for early screening, where a reliable assessment must be produced from only a few recordings.

\section{Computational Efficiency}
\label{sec:app_efficiency}

\begin{table}[t]
    \centering
    \setlength{\tabcolsep}{1mm}
    \small
    \begin{tabular}{l|rrrr}
    \toprule
    Method & Params & GFLOPs & Latency & Peak Mem \\
    \midrule
    Flex-MoE & 1.2M & 0.03 & 4.58ms & 54.5MB \\
    SimMLM & 0.6M & 1.19 & 18.30ms & 91.8MB \\
    Transformer & 1.8M & 43.06 & 4.25ms & 1080.3MB \\
    Performer & 1.8M & 18.92 & 2.28ms & 133.3MB \\
    Mega-chunk & 1.9M & 16.24 & 11.87ms & 899.3MB \\    
    DepMamba & 7.7M & 42.53 & 2.90ms & 364.7MB \\
    \textbf{DepM$^3$ (Ours)} & 53.2M & 441.03 & 36.57ms & 550.6MB \\
    \bottomrule
    \end{tabular}
    \caption{Model size and inference cost at a sequence length of 4{,}000 frames (batch size 1, single NVIDIA RTX PRO 6000 GPU). GFLOPs are measured using the PyTorch profiler, which does not capture selective-scan kernels; values are for relative comparison. Flex-MoE mean-pools the input sequence, so its cost is nearly independent of sequence length.}
    \label{tab:efficiency}
\end{table}

Table~\ref{tab:efficiency} compares the model size and inference cost. DepM$^3$ is the largest model, reflecting its three-encoder ensemble and two MoE stages; nevertheless, its compute scales linearly with sequence length (FLOPs double as the length doubles, 55.2$\rightarrow$441.0 GFLOPs from 500 to 4,000 frames), and its measured latency remains nearly flat over the same range (34.2$\rightarrow$36.6ms), so a roughly 67-minute recording is processed in under 40ms, comfortably within real-time requirements for screening pipelines. Flex-MoE appears nearly free because it mean-pools inputs before processing, at the price of the robustness limitations shown in Table~\ref{tab:missing_baseline}, and DepMamba is fast but supports only a bimodal fixed fusion path. We also include Performer~\cite{choromanski2021rethinking} and Mega-chunk~\cite{ma2023mega} as efficient-transformer baselines, reimplemented and trained on the same features and splits as DepM$^3$. Both are far lighter than DepM$^3$, yet they reach only 79.44 and 77.57 F1 on D-Vlog, compared with 84.82 for DepM$^3$.

\section{Embedding Space Analysis}
\label{sec:embedding_space}

\begin{figure*}[t]
    \centering
    
    \includegraphics[width=0.97\linewidth]{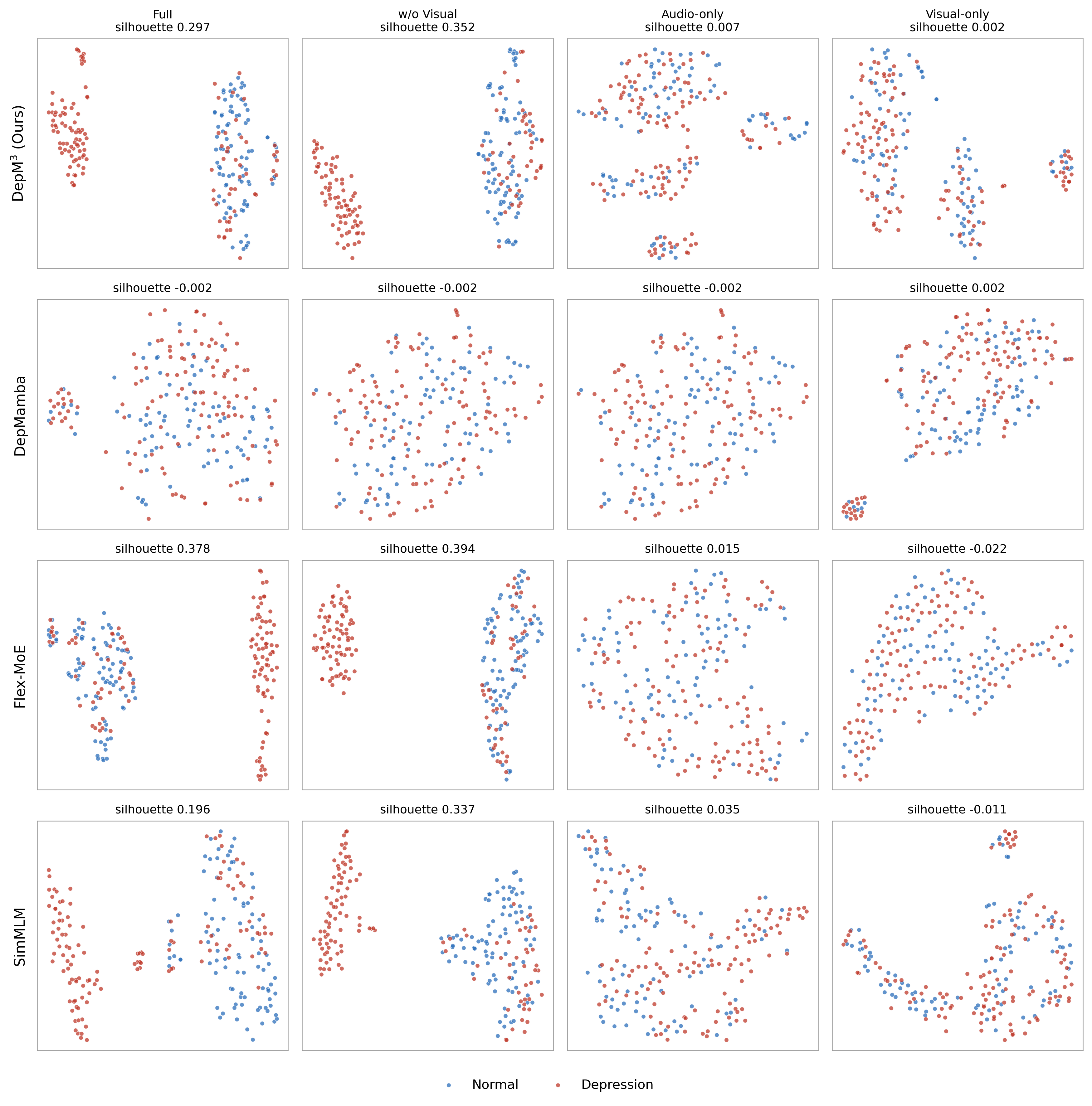}
    \caption{t-SNE projections of the representations on the D-Vlog test set under four modality-availability conditions. Rows are models and colors denote the ground-truth label; each panel reports the silhouette score of the depression/normal split computed in the original (un-projected) embedding space.}
    \label{fig:embedding_space}
\end{figure*}

\begin{table}[t]
    \centering
    \setlength{\tabcolsep}{1mm}
    \small
    \begin{tabular}{l|cccc}
    \toprule
    Model & Full & w/o Visual & Audio-only & Visual-only \\
    \midrule
    DepMamba & $-$0.002 & $-$0.002 & $-$0.002 & 0.002 \\
    Flex-MoE & \textbf{0.378} & \textbf{0.394} & 0.015 & $-$0.022 \\
    SimMLM & 0.196 & 0.337 & \textbf{0.035} & $-$0.011 \\
    \textbf{DepM$^3$ (Ours)} & 0.297 & 0.352 & 0.007 & \textbf{0.002} \\
    \bottomrule
    \end{tabular}
    \caption{Silhouette score of the pre-classifier embedding under each shared modality condition on D-Vlog, computed in the original embedding space. Higher is better; corresponding F1 scores are in Table~\ref{tab:missing_baseline}.}
    \label{tab:embedding_silhouette}
\end{table}

While Table~\ref{tab:missing_baseline} reports how well each model predicts under missing modalities, we further analyze how the learned representation itself is affected. Figure~\ref{fig:embedding_space} projects the representation entering each model's classifier with t-SNE, and Table~\ref{tab:embedding_silhouette} reports the corresponding silhouette scores. DepMamba shows no apparent class structure in any condition (silhouette $\approx 0.00$), whereas applying presence-conditioned routing to the same backbone yields a visibly separated arrangement under complete inputs ($0.297$) and an even clearer separation once the visual stream is removed ($0.352$). The two-stage MoE therefore reorganizes the representation rather than only re-weighting a fixed one.

With complete inputs, Flex-MoE attains the highest silhouette ($0.378$), and both baselines keep a well-separated layout when a single modality is dropped, but that separation does not survive severe availability shifts, where every model falls to $\le 0.035$ and the panels look correspondingly overlapping, yet detection performance still diverges sharply (Table~\ref{tab:missing_baseline}), with Flex-MoE degenerating to predicting a single class in the audio-only condition while DepM$^3$ retains the best scores.

\end{document}